\documentclass[11pt, a4paper, logo, copyright, nonumbering]{xiaomi}

\usepackage[authoryear, sort&compress, round]{natbib}
\usepackage{caption}
\usepackage{xspace}
\usepackage{pifont}
\usepackage{multirow}
\usepackage{hyperref}
\useOriginalUrlSetting
\usepackage{wrapfig}
\usepackage{graphicx}
\usepackage{amsfonts}
\usepackage{amsmath}
\usepackage{amssymb}
\usepackage{adjustbox}
\usepackage[bottom]{footmisc}
\usepackage{subcaption}
\usepackage{makecell}
\usepackage{float}
\usepackage{threeparttable}
\usepackage{tikz}
\usetikzlibrary{positioning,calc,arrows.meta,decorations.pathreplacing,fit,backgrounds}
\usepackage{cleveref}
\usepackage{array}
\definecolor{linkblue}{HTML}{1F4E8C}
\hypersetup{pdftitle={Scaling Looped Language Models: Regularization and Efficiency in Depth},pdfauthor={Boyi Zeng, Jianyu Wei, Bo Yang, Zekang Li, Shijie Cao, Zhouhan Lin, Fuli Luo},colorlinks=true,allcolors=linkblue}
\definecolor{xiaomiorange}{HTML}{FF6901}
\definecolor{cVanilla}{HTML}{52514E}
\definecolor{cExptied}{HTML}{EB6834}
\definecolor{cUpcyc}{HTML}{9B59D0}
\definecolor{cModel}{HTML}{1BAF7A}
\definecolor{cLayer}{HTML}{2A78D6}

\newcommand{\vanilla}{vanilla\xspace}
\newcommand{\modelloop}{model loop\xspace}
\newcommand{\layerloop}{layer loop\xspace}
\newcommand{\Modelloop}{Model loop\xspace}
\newcommand{\Layerloop}{Layer loop\xspace}
\newcommand{\Vanilla}{Vanilla\xspace}
\newcommand{\exptied}{expert-tied loop\xspace}
\newcommand{\Exptied}{Expert-tied loop\xspace}
\newcommand{\upcyc}{upcycling\xspace}
\newcommand{\Upcyc}{Upcycling\xspace}
\newcommand{\upcycmodel}{upcycled model\xspace}
\makeatletter
\newcommand{\val}[1]{\ifcsname val@#1\endcsname\csname val@#1\endcsname\else\errmessage{undefined number: #1}\textbf{??}\fi}
\newcommand{\setval}[2]{\expandafter\gdef\csname val@#1\endcsname{#2}}
\makeatother
\setval{add-exptied-pct}{0.74}
\setval{add-upcyc-pct}{38}
\setval{add-upcyc-pct-1}{38.2}
\setval{add-exptied-b}{5.3}
\setval{add-exptied-b-2}{5.26}
\setval{add-upcyc-b}{271}
\setval{add-upcyc-b-1}{271.0}
\setval{block-experts-b}{265.8}
\setval{expert-share-pct}{98}
\setval{total-b}{708.9}
\setval{seen-reach-2}{24}
\setval{seen-reach-3}{46}
\setval{seen-reach-4}{62}
\setval{seen-reach-5}{82}
\setval{rep-share-late}{92}
\setval{train-excess}{0.014}
\setval{ho-vanilla}{0.643}
\setval{ood-vanilla}{1.756}
\setval{ho-exptied}{0.571}
\setval{ood-exptied}{1.699}
\setval{ho-upcyc}{0.573}
\setval{ood-upcyc}{1.702}
\setval{ho-loop}{0.582}
\setval{ood-loop}{1.710}
\setval{ho-gain}{0.072}
\setval{ho-gain-pct}{11}
\setval{ho-gain-ep1}{0.030}
\setval{gain-ep1-27}{0.023}
\setval{ho-gain-ep8}{0.105}
\setval{gain-ep8-27}{0.036}
\setval{rise-vanilla}{0.082}
\setval{rise-exptied}{0.042}
\setval{cross-tok}{46}
\setval{ood-gain}{0.057}
\setval{ood-gain-pct}{3.2}
\setval{dswe-vanilla}{23.0}
\setval{dswe-exptied}{44.0}
\setval{dswe-upcyc}{45.1}
\setval{dswe-loop}{37.2}
\setval{dswe-diff}{20.9}
\setval{ab-vanilla}{35.8}
\setval{ab-exptied}{44.3}
\setval{ab-upcyc}{44.8}
\setval{ab-diff}{8.5}
\setval{int-vanilla}{40.5}
\setval{int-exptied}{49.7}
\setval{int-upcyc}{47.2}
\setval{traj-dswe-less}{32}
\setval{traj-ab-less}{11}
\setval{traj-int-less}{36}
\setval{tok-dswe-vanilla}{122}
\setval{req-dswe-vanilla}{185}
\setval{tok-dswe-exptied}{83}
\setval{req-dswe-exptied}{123}
\setval{tok-ab-vanilla}{8.8}
\setval{tok-ab-exptied}{7.8}
\setval{tok-int-vanilla}{77}
\setval{req-int-vanilla}{103}
\setval{tok-int-exptied}{49}
\setval{req-int-exptied}{66}
\setval{both-tok-dswe-vanilla}{104}
\setval{both-tok-dswe-exptied}{70}
\setval{both-n-dswe}{47}
\setval{both-dswe-less}{32}
\setval{both-tok-ab-vanilla}{8.0}
\setval{both-tok-ab-exptied}{6.8}
\setval{both-n-ab}{170}
\setval{both-ab-less}{14}
\setval{both-tok-int-vanilla}{54}
\setval{both-tok-int-exptied}{34}
\setval{both-n-int}{98}
\setval{both-int-less}{38}
\setval{train-gap-upcyc}{0.017}
\setval{probe-n-seen}{75}
\setval{probe-n-unseen}{89}
\setval{probe-seen-ep8}{0.029}
\setval{probe-unseen-ep8}{0.089}
\setval{copy-sft-87}{5.2}
\setval{copy-a-162}{79}
\setval{a-params}{24}
\setval{a-params-1}{24.1}
\setval{a-rep-share}{85}
\setval{a-reads}{6.9}
\setval{a-train-gap}{0.092}
\setval{a-add-exptied}{0.5}
\setval{a-add-upcyc}{53}
\setval{a-up-above}{0.020}
\setval{a-loop-below}{0.060}
\setval{a-lr-ratio-pre}{0.56}
\setval{dswe-ml-diff}{6.8}
\setval{ll-ho-gain}{0.027}
\setval{ml-ho-gain-67}{0.053}
\setval{dswe-layer-67}{22.7}
\setval{dswe-loop-67}{38.9}
\setval{ml-ho-gain-ep8}{0.090}
\setval{ml-ood-gain}{0.046}
\setval{s-lr-peak}{2.66}
\setval{s-train-deep18}{0.729}
\setval{s-train-exptied}{0.851}
\setval{s-loops-below-lo}{0.020}
\setval{s-loops-below-hi}{0.053}
\setval{s-deep-above}{0.106}
\setval{s-rest-ho}{0.016}
\setval{nr-ood-gain}{0.041}
\setval{nr-dswe-vanilla}{5.1}
\setval{nr-dswe-loop}{18.6}
\setval{nr-train-gap}{0.025}

\newcommand{\Figref}[1]{Figure~{\ref{#1}}}
\newcommand{\tabref}[1]{Table~{\ref{#1}}}
\newcommand{\secref}[1]{Section~{\ref{#1}}}

\begin{abstract}
    Looped language models execute a block of layers more than once with shared weights, which adds computational depth without adding parameters. Controlled studies have so far stopped at tens of billions of parameters. We \textbf{scale looping to a 700B-parameter mixture-of-experts (MoE) language model} built on the \textbf{HySparse2} architecture: we add a second pass over a 22-layer block of its self-decoder, fine-tune on agentic trajectories, and compare three loops with the unlooped model and depth upcycling, which gives the second pass its own copy of the block. The best of the three, the \emph{expert-tied loop}, shares only the experts between its two passes; we call HySparse2 with this loop \textbf{MiMiMo}. At this scale, looping is \textbf{parameter-efficient}: this loop adds \val{add-exptied-pct}\% to the parameter count, yet ends with the lowest validation and held-out losses of all models and matches depth upcycling, which adds \val{add-upcyc-pct}\%, on three agentic benchmarks. It is \textbf{self-regularizing}: on trajectories seen up to eight times, the looped model ends with a \textit{higher} training loss than the unlooped model but an \val{ho-gain-pct}\% \textit{lower} validation loss, a gain that grows with repetition; under heavier training of a smaller model, where depth without shared weights overfits, the loop overtakes depth upcycling. And it is \textbf{token-efficient}: the looped model's pass rates are \val{ab-diff} to \val{dswe-diff} points higher than the unlooped model's with \val{traj-ab-less}\% to \val{traj-int-less}\% fewer generated tokens per rollout.

\end{abstract}

\begin{document}

{
\renewcommand{\absfont}{\linespread{1.08}\fontsize{11}{12}\selectfont}
\makeatletter
\patchcmd{\abscontent}{\vspace{5ex}}{\vspace{2.2ex}}{}{\errmessage{abscontent: the space under the Abstract heading was not found}}
\makeatother
\bgroup
\setlength{\parindent}{0pt}
\vspace*{-12pt}
\begin{adjustwidth}{0pt}{0pt}
\begin{center}
{\titlefont Scaling Looped Language Models:\\[2pt] Regularization and Efficiency in Depth \par}
{
\vskip3pt
{\normalfont\sffamily\fontsize{11}{15}\selectfont
Boyi Zeng$^{1,2,*}$ ~~~
Jianyu Wei$^{1}$ ~~~
Bo Yang$^{1}$ ~~~
Zekang Li$^{1}$ \\
Shijie Cao$^{1}$ ~~~
Zhouhan Lin$^{2}$ ~~~
Fuli Luo$^{1,\diamond,\dagger}$} \\
\vskip4pt
{\normalfont\sffamily\fontsize{11}{15}\selectfont $^{1}$LLM-Core Xiaomi ~~~ $^{2}$LUMIA Lab, Shanghai Jiao Tong University}
\vskip4pt
}
\end{center}
\end{adjustwidth}
\egroup
{\abscontent}
\thispagestyle{firststyle}
}

\renewcommand{\thefootnote}{\fnsymbol{footnote}}
\footnotetext[0]{$^{*}$Work done during an internship at Xiaomi.\quad $^{\diamond}$Corresponding author.\quad $^{\dagger}$Team Lead.}
\renewcommand{\thefootnote}{\arabic{footnote}}

\par\addvspace{10pt}
\noindent\begin{minipage}{\linewidth}
    \centering
    \hypersetup{hidelinks}
    \includegraphics[width=\linewidth]{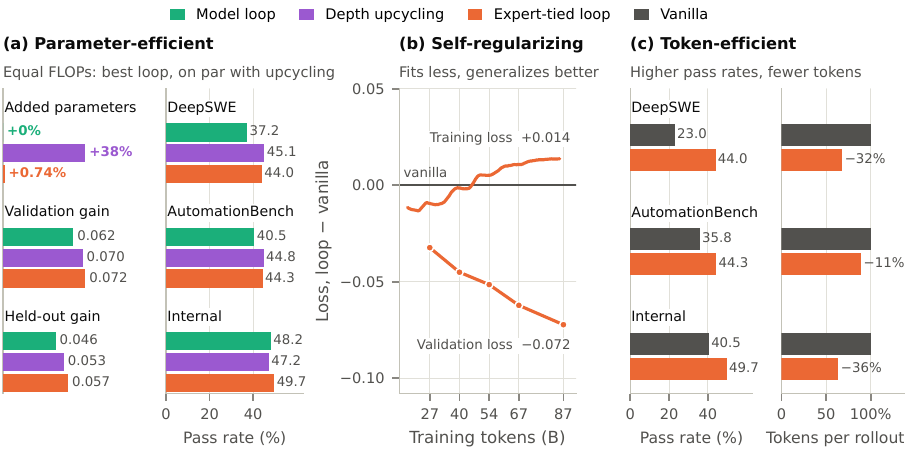}
    \captionsetup{font={footnotesize,stretch=1},skip=4pt,justification=justified,singlelinecheck=true,hypcap=false}
    \captionof{figure}{\textbf{Looping in a 700B-parameter model is parameter-efficient, self-regularizing, and token-efficient.} Supervised fine-tuning (SFT) of an MoE model on agentic trajectories seen up to eight times, for 87B tokens. \textbf{(a)}~Three ways to add a second pass over a 22-layer block, at equal FLOPs: the \modelloop shares every weight between the two passes, depth upcycling nothing, and the \exptied (the loop of MiMiMo) only the experts. Added parameters, loss gains over the unlooped (\vanilla) model on unseen trajectories from the training sources (validation) and from other sources (held-out), and pass rates. \textbf{(b, c)}~The \exptied against the \vanilla model. \textbf{(b)}~Differences in training and validation loss. \textbf{(c)}~Pass rates, and tokens generated per rollout relative to the \vanilla model.}
    \label{fig:overview}
\end{minipage}\par
\newpage

\section{Introduction}
\label{sec:intro}

Looped language models execute a block of layers several times per token, with shared weights~\citep{dehghani2019universal,lan2020albert,giannou2023looped,bae2025relaxed}. A loop adds computational depth, in training and at test time, without adding parameters~\citep{saunshi2025reasoning,geiping2025scaling,zhu2025ouro}. So far, however, controlled comparisons of looped models have reached at most tens of billions of parameters, and most of these models were trained from scratch~\citep{csordas2024moeut,wang2026smelt,sun2026universalyoco,chen2026growth,gao2026loopie}. Two questions remain open: which loop one should build in a model an order of magnitude larger, and whether it still pays off there, on the agentic tasks that such models are trained for.

We scale looping to a mixture-of-experts (MoE) language model with about 700B parameters, built on the HySparse2 architecture~\citep{hysparse2}, and compare three loops under controlled conditions; to our knowledge, this is the first controlled study of looping at this scale. Each loop adds a second pass over a 22-layer block of the pretrained model's self-decoder, and all models are fine-tuned on the same long-horizon agentic trajectories (\Figref{fig:overview}). The loops differ in the order of execution and in what the two passes share (\Figref{fig:variants}b). We compare them with the unlooped model and with depth upcycling, which adds the same second pass but gives it weights of its own, and we repeat the comparison under heavier training of a smaller model, in continued pretraining and from scratch.

How a loop is built matters (\secref{sec:design}): looping over the whole block generalizes better than repeating each layer in place, and in the 700B model the loop that works best shares only the experts between its two passes. We call it the \emph{expert-tied loop}; below, ``the loop'' refers to it. The resulting architecture, \textbf{MiMiMo}, combines HySparse2 attention, a loop over the self-decoder, and experts tied between the two passes (\Figref{fig:variants}a). We find that looping pays off at this scale, on three counts:

\begin{itemize}[leftmargin=1.2em, itemsep=2pt]
    \item \textbf{Parameter-efficient (\secref{sec:design}).} The loop adds \val{add-exptied-pct}\% to the parameter count. Depth upcycling adds \val{add-upcyc-pct}\% for the same second pass at the same compute; after fine-tuning, the loop has the lowest validation and held-out losses of all models and matches upcycling on all three benchmarks, with one-fiftieth of the added parameters (Figures~\ref{fig:overview}a and~\ref{fig:match}).
    \item \textbf{Self-regularizing (\secref{sec:regularization}).} A loop regularizes by its structure alone. High-quality data are scarce and are therefore trained on repeatedly; on trajectories seen up to eight times, the loop ends with a \emph{higher} training loss than the unlooped (\vanilla) model, yet its validation loss is \val{ho-gain} (\val{ho-gain-pct}\%) \emph{lower}, and the gain grows with repetition (Figures~\ref{fig:overview}b and~\ref{fig:marks}). What regularizes is the sharing, not the depth: under the heavier training of a smaller model, depth without shared weights overfits, and the loop overtakes depth upcycling (Figures~\ref{fig:heavy} and~\ref{fig:scratch}).
    \item \textbf{Token-efficient (\secref{sec:token}).} With the loop, the model does more with fewer tokens. It solves \val{dswe-exptied}\% of DeepSWE rollouts against \val{dswe-vanilla}\% for the \vanilla model and is ahead on two further benchmarks, with \val{traj-ab-less}\% to \val{traj-int-less}\% fewer generated tokens per rollout (Figures~\ref{fig:overview}c and~\ref{fig:rollout}).
\end{itemize}

\section{Setup}
\label{sec:setup}

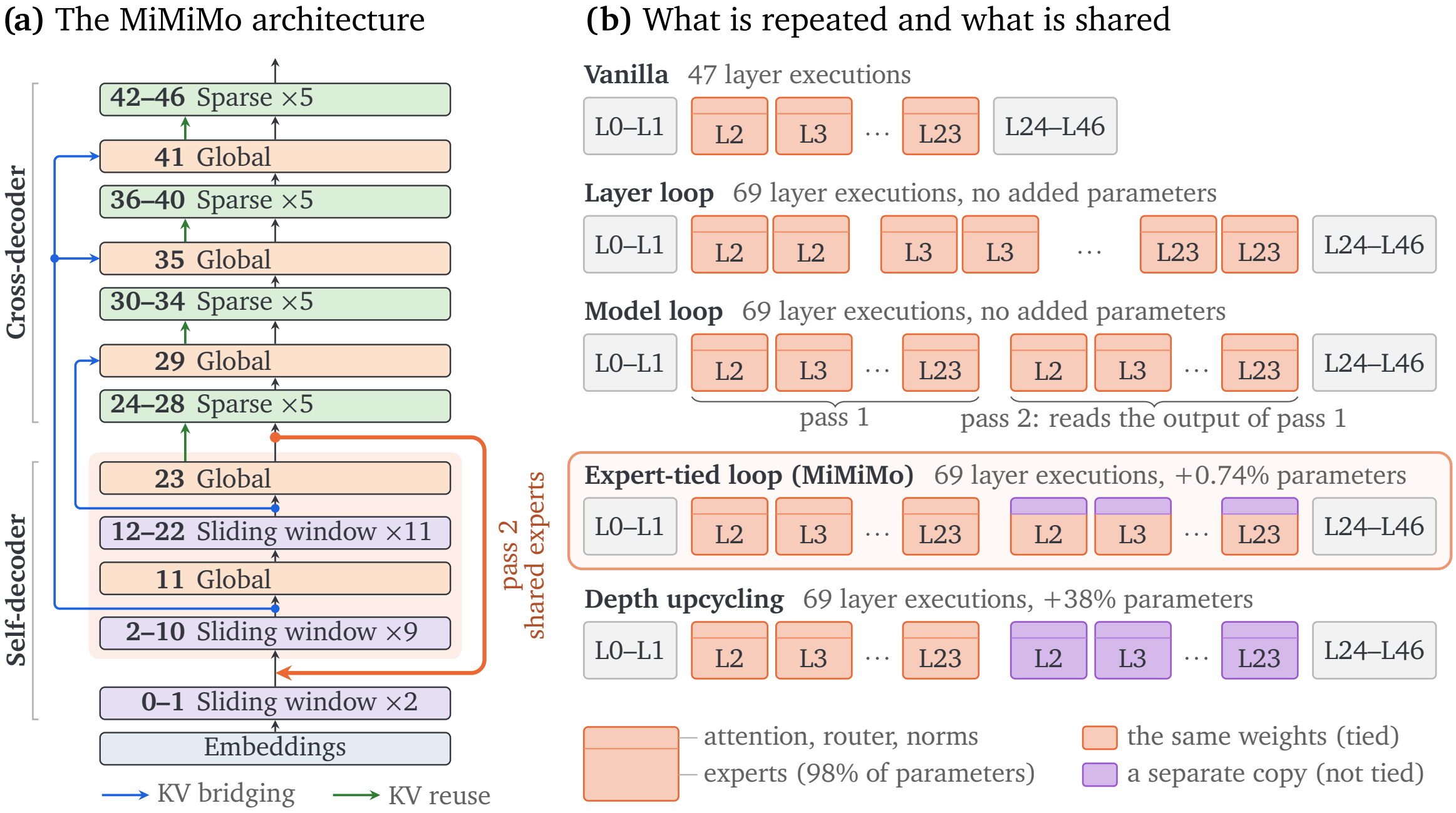
\begin{figure}[t]
    \centering
    \definecolor{archSWA}{HTML}{E6DFF3}%
\definecolor{archGlob}{HTML}{FCE1CC}%
\definecolor{archSpa}{HTML}{DBEED7}%
\definecolor{archEmb}{HTML}{E4EBF2}%
\definecolor{archInk}{HTML}{33373D}%
\definecolor{archBlue}{HTML}{1D63E0}%
\definecolor{archReuse}{HTML}{2E7D32}%
\colorlet{lvA}{cExptied}\colorlet{lvAfill}{cExptied!34}%
\colorlet{lvB}{cUpcyc}\colorlet{lvBfill}{cUpcyc!42}%
\providecommand{\lvrow}[5]{\node[#2] (#1) at (\lvxc,#3) {\makebox[0.80cm][r]{\textbf{#4}}\hspace{0.42em}\makebox[2.58cm][l]{#5}};}%
\providecommand{\lvdots}[2]{\foreach \d in {-0.10,0,0.10}{\fill[gray!70!black] ({#1+\d},{#2}) circle[radius=0.45pt];}}%
\providecommand{\lvbox}[5]{%
  \begin{scope}
    \clip[rounded corners=1.3pt] ({#1},{#2}) rectangle ++(\lvw,\lvh);
    \fill[#5fill] ({#1},{#2}) rectangle ++(\lvw,{\lvh-\lvs});
    \fill[#4fill] ({#1},{#2+\lvh-\lvs}) rectangle ++(\lvw,\lvs);
  \end{scope}
  \begin{scope}
    \clip ({#1-0.05},{#2-0.05}) rectangle ({#1+\lvw+0.05},{#2+\lvh-\lvs});
    \draw[rounded corners=1.3pt, line width=0.5pt, #5] ({#1},{#2}) rectangle ++(\lvw,\lvh);
  \end{scope}
  \begin{scope}
    \clip ({#1-0.05},{#2+\lvh-\lvs}) rectangle ({#1+\lvw+0.05},{#2+\lvh+0.05});
    \draw[rounded corners=1.3pt, line width=0.5pt, #4] ({#1},{#2}) rectangle ++(\lvw,\lvh);
  \end{scope}
  \draw[line width=0.4pt, #4!75] ({#1},{#2+\lvh-\lvs}) -- ++(\lvw,0);
  \node[inner sep=0pt, text=archInk] at ({#1+0.5*\lvw},{#2+0.5*(\lvh-\lvs)}) {#3};}%
\providecommand{\lvpass}[4]{\lvbox{#1}{#2}{L2}{#3}{#4}\lvbox{#1+0.89}{#2}{L3}{#3}{#4}\lvdots{#1+1.96}{#2+0.5*(\lvh-\lvs)}\lvbox{#1+2.23}{#2}{L23}{#3}{#4}}%
\providecommand{\lvends}[2]{\node[lvplain, minimum width=0.98cm] at (6.64,{#1+0.5*\lvh}) {L0--L1};\node[lvplain, minimum width=1.30cm] at ({#2+0.65},{#1+0.5*\lvh}) {L24--L46};}%
\def\lvxc{2.89}%
\def\lvw{0.80}\def\lvh{0.60}\def\lvs{0.17}%
\begin{tikzpicture}[x=1cm,y=1cm,font=\sffamily\scriptsize,
  archbox/.style={rectangle, rounded corners=1.5pt, draw=archInk, line width=0.45pt, minimum width=3.70cm, minimum height=0.34cm, inner sep=0pt, text=archInk},
  swa/.style={archbox, fill=archSWA}, glb/.style={archbox, fill=archGlob}, spa/.style={archbox, fill=archSpa}, emb/.style={archbox, fill=archEmb},
  hid/.style={-{Stealth[length=2.6pt,width=2.6pt]}, line width=0.5pt, archInk},
  brg/.style={-{Stealth[length=3.2pt,width=3pt]}, line width=0.7pt, archBlue, rounded corners=1.5pt},
  reu/.style={-{Stealth[length=3.2pt,width=3pt]}, line width=0.7pt, archReuse},
  loopback/.style={-{Stealth[length=5pt,width=4.6pt]}, line width=1.2pt, cExptied, rounded corners=4pt},
  side/.style={font=\sffamily\scriptsize\bfseries, text=archInk, rotate=90, inner sep=0pt},
  ptitle/.style={anchor=base west, inner sep=0pt, font=\sffamily\small, text=black},
  rowlab/.style={anchor=base west, inner sep=0pt, font=\sffamily\scriptsize, text=gray!75!black},
  lvplain/.style={rectangle, rounded corners=1.3pt, draw=gray!55, fill=gray!10, line width=0.5pt, inner sep=0pt, minimum height=\lvh cm, text=archInk},
  brc/.style={decorate, decoration={brace, mirror, amplitude=3pt}, gray!70!black},
  note/.style={font=\sffamily\scriptsize, text=gray!75!black, inner sep=0pt}]
\node[ptitle] at (0,8.180) {\textbf{(a)} The MiMiMo architecture};
\fill[cExptied!12, rounded corners=3pt] (0.920,1.540) rectangle (4.860,3.720);
\draw[brg] (\lvxc,3.130) -- (0.78,3.130) -- (0.78,4.690) -- (1.040,4.690);
\draw[brg] (\lvxc,2.070) -- (0.56,2.070) -- (0.56,6.850) -- (1.040,6.850);
\draw[brg] (0.56,5.770) -- (1.040,5.770);
\fill[archBlue] (0.56,5.770) circle (1.3pt);
\node[emb] (e) at (\lvxc,0.590) {Embeddings};
\lvrow{s0}{swa}{1.070}{0--1}{Sliding window $\times$2}
\lvrow{s1}{swa}{1.810}{2--10}{Sliding window $\times$9}
\lvrow{s2}{glb}{2.390}{11}{Global}
\lvrow{s3}{swa}{2.870}{12--22}{Sliding window $\times$11}
\lvrow{s4}{glb}{3.450}{23}{Global}
\lvrow{c0}{spa}{4.210}{24--28}{Sparse $\times$5}
\lvrow{c1}{glb}{4.690}{29}{Global}
\lvrow{c2}{spa}{5.290}{30--34}{Sparse $\times$5}
\lvrow{c3}{glb}{5.770}{35}{Global}
\lvrow{c4}{spa}{6.370}{36--40}{Sparse $\times$5}
\lvrow{c5}{glb}{6.850}{41}{Global}
\lvrow{c6}{spa}{7.450}{42--46}{Sparse $\times$5}
\foreach \a/\b in {e/s0,s0/s1,s1/s2,s2/s3,s3/s4,s4/c0,c0/c1,c1/c2,c2/c3,c3/c4,c4/c5,c5/c6}{\draw[hid] (\a.north) -- (\b.south);}
\draw[hid] (c6.north) -- ++(0,0.26);
\fill[archBlue] (\lvxc,3.130) circle (1.3pt);
\fill[archBlue] (\lvxc,2.070) circle (1.3pt);
\foreach \a/\b in {s4/c0,c1/c2,c3/c4,c5/c6}{\draw[reu] ([xshift=-0.95cm]\a.north) -- ([xshift=-0.95cm]\b.south);}
\fill[cExptied] (\lvxc,3.880) circle[radius=1.6pt];
\draw[loopback] (\lvxc,3.880) -- (5.100,3.880) -- (5.100,1.390) -- (\lvxc,1.390);
\node[rotate=90, inner sep=0pt, text=cExptied!75!black, align=center] at (5.520,2.635) {pass 2\\[-1.5pt]shared experts};
\node[side] at (0.14,2.260) {Self-decoder};
\node[side] at (0.14,5.830) {Cross-decoder};
\draw[gray!60, line width=0.5pt] (0.39,0.900) -- (0.33,0.900) -- (0.33,3.620) -- (0.39,3.620);
\draw[gray!60, line width=0.5pt] (0.39,4.040) -- (0.33,4.040) -- (0.33,7.620) -- (0.39,7.620);
\draw[brg] (1.060,0.10) -- ++(0.50,0);
\node[note, anchor=west] at (1.640,0.10) {KV bridging};
\draw[reu] (3.500,0.10) -- ++(0.50,0);
\node[note, anchor=west] at (4.080,0.10) {KV reuse};
\node[ptitle] at (6.15,8.180) {\textbf{(b)} What is repeated and what is shared};
\node[rowlab] at (6.15,7.620) {{\color{archInk}\textbf{Vanilla}}\hspace{0.7em}47 layer executions};
\lvends{6.870}{10.480}
\lvpass{7.290}{6.870}{lvA}{lvA}
\node[rowlab] at (6.15,6.370) {{\color{archInk}\textbf{Layer loop}}\hspace{0.7em}69 layer executions, no added parameters};
\lvends{5.620}{13.850}
\lvbox{7.290}{5.620}{L2}{lvA}{lvA}\lvbox{8.150}{5.620}{L2}{lvA}{lvA}
\lvbox{9.290}{5.620}{L3}{lvA}{lvA}\lvbox{10.150}{5.620}{L3}{lvA}{lvA}
\lvbox{12.030}{5.620}{L23}{lvA}{lvA}\lvbox{12.890}{5.620}{L23}{lvA}{lvA}
\lvdots{11.490}{5.835}
\node[rowlab] at (6.15,5.120) {{\color{archInk}\textbf{Model loop}}\hspace{0.7em}69 layer executions, no added parameters};
\lvends{4.370}{13.850}
\lvpass{7.290}{4.370}{lvA}{lvA}
\lvpass{10.660}{4.370}{lvA}{lvA}
\draw[brc] (7.290,4.310) -- (10.320,4.310) node[midway, below=3pt, note] {pass 1};
\draw[brc] (10.660,4.310) -- (13.690,4.310) node[midway, below=3pt, note] {pass 2: reads the output of pass 1};
\draw[rounded corners=4pt, draw=cExptied!70, line width=0.8pt, fill=cExptied!4] (5.990,2.490) rectangle (15.310,3.720);
\node[rowlab] at (6.15,3.390) {{\color{archInk}\textbf{Expert-tied loop (MiMiMo)}}\hspace{0.7em}69 layer executions, +\val{add-exptied-pct}\% parameters};
\lvends{2.640}{13.850}
\lvpass{7.290}{2.640}{lvA}{lvA}
\lvpass{10.660}{2.640}{lvB}{lvA}
\node[rowlab] at (6.15,2.080) {{\color{archInk}\textbf{Depth upcycling}}\hspace{0.7em}69 layer executions, +\val{add-upcyc-pct}\% parameters};
\lvends{1.330}{13.850}
\lvpass{7.290}{1.330}{lvA}{lvA}
\lvpass{10.660}{1.330}{lvB}{lvB}
\begingroup\def\lvw{1.00}\def\lvh{0.78}\def\lvs{0.23}\lvbox{6.15}{0.04}{}{lvA}{lvA}\endgroup
\draw[gray!60, line width=0.4pt] (7.15,0.705) -- (7.35,0.705);
\node[note, anchor=west] at (7.41,0.705) {attention, router, norms};
\draw[gray!60, line width=0.4pt] (7.15,0.315) -- (7.35,0.315);
\node[note, anchor=west] at (7.41,0.315) {experts (\val{expert-share-pct}\% of parameters)};
\fill[lvAfill, draw=lvA, line width=0.5pt, rounded corners=1pt] (11.42,0.585) rectangle ++(0.36,0.24);
\node[note, anchor=west] at (11.88,0.705) {the same weights (tied)};
\fill[lvBfill, draw=lvB, line width=0.5pt, rounded corners=1pt] (11.42,0.195) rectangle ++(0.36,0.24);
\node[note, anchor=west] at (11.88,0.315) {a separate copy (not tied)};
\end{tikzpicture}%
    \caption{\textbf{The MiMiMo architecture and the models we compare.} \textbf{(a)}~MiMiMo has the attention layout of HySparse2 and executes layers 2--23 of its self-decoder twice: the arrow sends the output of layer 23 back to layer 2, and the two passes share the experts. Without the arrow this is the \vanilla model. The cross-decoder reads the second pass through KV bridging (blue) and KV reuse (green). \textbf{(b)}~The layers of each model in their order of execution. A color is a set of weights: a cell that is orange again is the same weights executed again, and purple is a second copy with weights of its own. The \layerloop repeats each layer in place. The \modelloop, the \exptied, and \upcyc repeat the block as a whole, and their two passes share every weight, only the experts, and nothing, respectively. The \exptied, framed, is the loop of MiMiMo and ``the loop'' of the text.}
    \label{fig:variants}
\end{figure}

\paragraph{Base model.} We study an MoE language model with about 700B parameters (about 24B active per token) and 47 layers, numbered 0--46, built on the HySparse2 architecture~\citep{hysparse2}. The first half, layers 0--23, is the self-decoder of a YOCO-style design~\citep{yoco}, with sliding-window attention everywhere except at two global layers, 11 and 23. The second half, the cross-decoder, computes no keys and values from its own hidden states: its global layers build theirs from the inputs of layers 11 and 23 (KV bridging), and its sparse layers reuse those of the global layer below them (KV reuse; \Figref{fig:variants}a). In an MoE layer a router sends each token to 8 of 384 \emph{experts}, which hold \val{expert-share-pct}\% of the parameters of the layers we loop over.

\paragraph{Three loops.} Each loop starts from the pretrained model and executes layers 2--23 twice, 69 layers per token instead of 47. The loops differ in the order of execution and in what the two passes share (\Figref{fig:variants}b). The \emph{\layerloop}~\citep{gao2026loopie} applies each layer of the block twice in place, with the same weights, the \textsc{Sequence} order of \citet{takase2023lessons}. The \emph{\modelloop} is the standard looped transformer: it executes the block twice as a whole, the second pass reads the output of the first, and the two passes share every weight. Neither adds parameters. The \emph{\exptied} executes the block in the order of the \modelloop, but its two passes share only the experts. Each pass has its own copy of everything else in a layer, such as attention, the router, and normalization; both copies start from the pretrained layer, and the extra copy adds \val{add-exptied-pct}\% to the parameter count. The \exptied gives the best results in the 700B model (\secref{sec:design}), so we report the main results for it. MiMiMo is the HySparse2 model with this loop (\Figref{fig:variants}a; \Figref{fig:arch} shows it unrolled).

\paragraph{Models we compare with.} Two models start from the same pretrained checkpoint as the loops. The \emph{\vanilla} model has no second pass. \emph{Depth upcycling} (\emph{upcycling} below) applies upcycling~\citep{komatsuzaki2023sparse} to depth: it copies layers 2--23 and trains the two copies separately, as in depthwise stacking~\citep{du2024stacking} and depth up-scaling~\citep{kim2024solar}. It executes 69 layers per token in the order of the loop, but its two passes share no layer weights, and it has \val{add-upcyc-pct}\% more parameters. We compare all models at equal training tokens.

\paragraph{Fine-tuning on agentic trajectories.} All models are trained by supervised fine-tuning (SFT) on long-horizon agentic trajectories (about 84K tokens on average) from 158 sources in software engineering, design, general assistance, computer use, and research. Such data are scarce, and the data recipe trains each source between one and eight times. All models see the same samples in the same order with the same hyperparameters. Training runs for 87B tokens, and we evaluate checkpoints at 27B, 40B, 54B, 67B, and 87B tokens; from 50B tokens on, \val{rep-share-late}\% of the samples in a batch are repeated ones. The \layerloop was stopped early; its last checkpoint is at 67B tokens.

\paragraph{Evaluation.} We run three agentic benchmarks: DeepSWE~\citep{deepswe}, 113 repository-level software-engineering tasks; AutomationBench~\citep{automationbench}, 600 business-workflow tasks; and an internal feature-request benchmark of 200 tasks in 167 repositories. A rollout is one attempt at a task; besides the pass rate we report the mean number of tokens that the model generates per rollout, reasoning included, and the mean number of model requests. We also measure the loss on trajectories that no model is trained on. The \emph{validation} set has 8555 unseen trajectories from the training sources, grouped by how often the recipe trains their source (once, 2--3, 4--6, or 8 times). The \emph{held-out} set has 5047 trajectories from 36 sources outside the training mixture. Losses are next-token cross-entropies (natural logarithm) averaged over all supervised tokens of a set. Appendices~\ref{app:model} and~\ref{app:setup} give details, and Appendix~\ref{app:results} the full results.

\paragraph{Continued pretraining and pretraining from scratch.} Two further runs train a smaller model more heavily, on repeated text: a 12-layer model of the same family (\val{a-params}B parameters) is trained on 162B tokens of web and code text, \val{a-rep-share}\% of them from a high-quality subset that is read about seven times. The \emph{continued-pretraining run} starts from the model's pretrained checkpoint, the \emph{from-scratch run} from random initialization. The second pass covers layers 1--6, and the loops are defined as in the SFT run. The continued-pretraining run also trains \upcyc. The from-scratch run, with no trained block to copy, trains instead an \emph{18-layer model}: each of its 18 layer executions per token has weights of its own, all initialized independently. For both runs we report the validation loss on the sources of the repeated data and on the other sources, and the held-out loss (Appendix~\ref{app:heavy}).

\section{What to Repeat and What to Share}
\label{sec:design}

\begin{figure}[!htb]
    \centering
    \includegraphics[width=\linewidth]{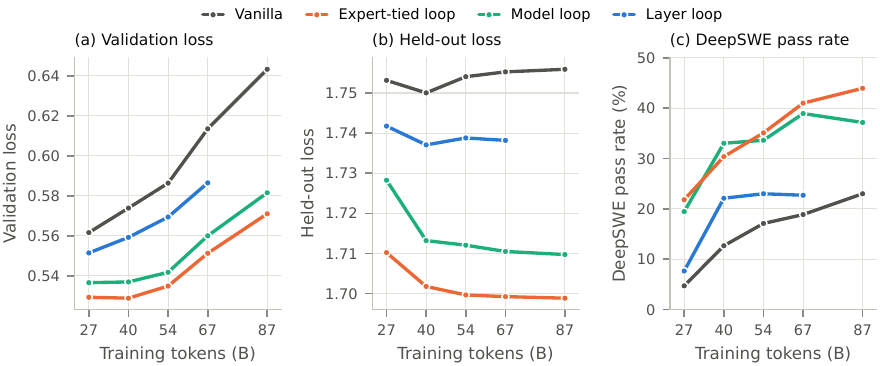}
    \caption{\textbf{In the SFT run the \exptied generalizes best of the three loops, and the \layerloop worst.} The \layerloop was stopped after its checkpoint at 67B tokens. \textbf{(a)}~Validation loss. \textbf{(b)}~Held-out loss. \textbf{(c)}~Pass rate on DeepSWE.}
    \label{fig:sharing}
\end{figure}

\begin{figure}[!htb]
    \centering
    \includegraphics[width=\linewidth]{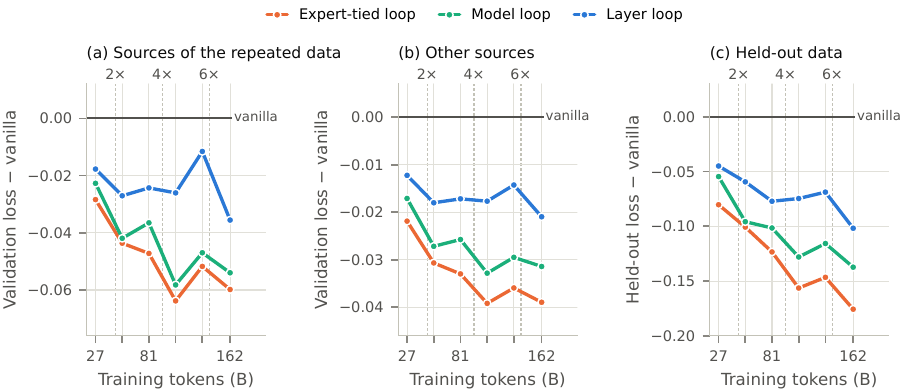}
    \caption{\textbf{In continued pretraining the three loops rank as in the SFT run.} Losses are differences from the \vanilla model; top labels mark 2, 4, and 6 completed readings of the repeated data. \textbf{(a, b)}~Validation loss on the sources of the repeated data and on the other sources. \textbf{(c)}~Held-out loss.}
    \label{fig:design12}
\end{figure}

\begin{figure}[!htb]
    \centering
    \includegraphics[width=\linewidth]{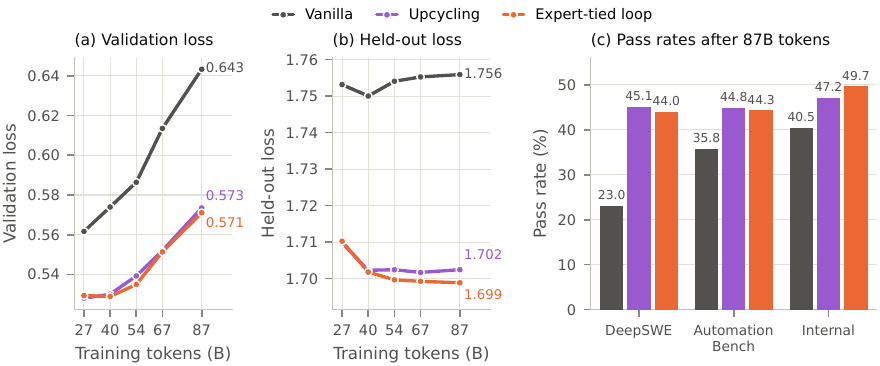}
    \caption{\textbf{In the SFT run the loop ends with lower losses than \upcyc and matches it on the benchmarks, with one-fiftieth of the added parameters.} \textbf{(a)}~Validation loss. \textbf{(b)}~Held-out loss. \textbf{(c)}~Pass rates after 87B tokens.}
    \label{fig:match}
\end{figure}

\textbf{How a loop is built matters. Looping over the whole block generalizes better than repeating each layer in place. In a pretrained model, sharing only the experts gives better results than sharing every weight. With one-fiftieth of the added parameters of \upcyc, which shares nothing, the \exptied ends with the lowest validation and held-out losses of all models and matches \upcyc on the benchmarks} (Figures~\ref{fig:sharing}, \ref{fig:design12}, and~\ref{fig:match}).

\paragraph{Repeat the whole block, not each layer.} The \layerloop and the \modelloop execute the same layers the same number of times, with the same weights and compute; they differ only in the order of execution. At its last checkpoint, at 67B tokens, the \layerloop is \val{ll-ho-gain} below the \vanilla model in validation loss, half of the \modelloop's gain of \val{ml-ho-gain-67}, and behind it on all three benchmarks, with \val{dswe-layer-67}\% against \val{dswe-loop-67}\% on DeepSWE (\Figref{fig:sharing}, \tabref{tab:app-sft}). The \modelloop is also ahead of the \layerloop in validation and held-out loss at all six checkpoints of both runs of the 12-layer model (\Figref{fig:design12}, Tables~\ref{tab:app-heavy} and~\ref{tab:app-scratch}).

\paragraph{In a pretrained model, share only the experts.} In the SFT run the \exptied's validation and held-out losses are lower than the \modelloop's at every checkpoint (\Figref{fig:sharing}a, b), and it ends ahead on all three benchmarks, on DeepSWE by \val{dswe-ml-diff} points (\val{dswe-exptied}\% against \val{dswe-loop}\%; \Figref{fig:sharing}c). In the continued-pretraining run its validation and held-out losses are likewise below the \modelloop's at all six checkpoints (\Figref{fig:design12}). From scratch, where the per-pass weights of the \exptied start from independent random initializations rather than from the same pretrained layer, the \modelloop ends ahead instead, by \val{s-rest-ho} in validation loss on the sources of the repeated data (\tabref{tab:app-scratch}).

\paragraph{With one-fiftieth of the added parameters, the loop has the lowest losses and matches \upcyc on the benchmarks.} \Upcyc adds the same second pass, at the same compute, but shares nothing: it gives the second pass its own experts as well and adds \val{add-upcyc-b}B parameters (\val{add-upcyc-pct}\%), against \val{add-exptied-b}B (\val{add-exptied-pct}\%) for the loop and none for the \modelloop (\Figref{fig:overview}a). From 40B tokens on, the loop has the lowest validation loss and the lowest held-out loss of all models. After 87B tokens its validation loss is \val{ho-exptied}, against \val{ho-upcyc} for \upcyc, \val{ho-loop} for the \modelloop, and \val{ho-vanilla} for the \vanilla model; its held-out loss is \val{ood-exptied}, against \val{ood-upcyc}, \val{ood-loop}, and \val{ood-vanilla}. No benchmark separates the loop from \upcyc: \val{dswe-exptied}\% against \val{dswe-upcyc}\% on DeepSWE, \val{ab-exptied}\% against \val{ab-upcyc}\% on AutomationBench, and \val{int-exptied}\% against \val{int-upcyc}\% on the internal benchmark. The second copy of the experts buys \upcyc a closer fit to the training data, by \val{train-gap-upcyc} in training loss, but no gain on unseen data.

\section{Looping Is Self-Regularizing}
\label{sec:regularization}

\textbf{On repeated data a loop acts as a structural regularizer: in the SFT run the loop fits the training data less closely than the \vanilla model but generalizes better, increasingly so as the data repeat. What regularizes is the sharing, not the depth: under the heavier training of the 12-layer model, depth without shared weights overfits, and the loop overtakes \upcyc} (Figures~\ref{fig:overview}b, \ref{fig:marks}, \ref{fig:heavy}, and~\ref{fig:scratch}).

Repetition matters because scarce high-quality data are trained on for several epochs, and repeated samples are easy to memorize: after a few repetitions the training loss keeps falling while the loss on unseen data tends to turn upward~\citep{hernandez2022scaling,muennighoff2023scaling,xue2023repeat}.

\subsection{In Fine-Tuning on Repeated Data, the Loop Fits Less but Generalizes Better}
\label{sec:reg-sft}

\begin{figure}[!htb]
    \centering
    \includegraphics[width=\linewidth]{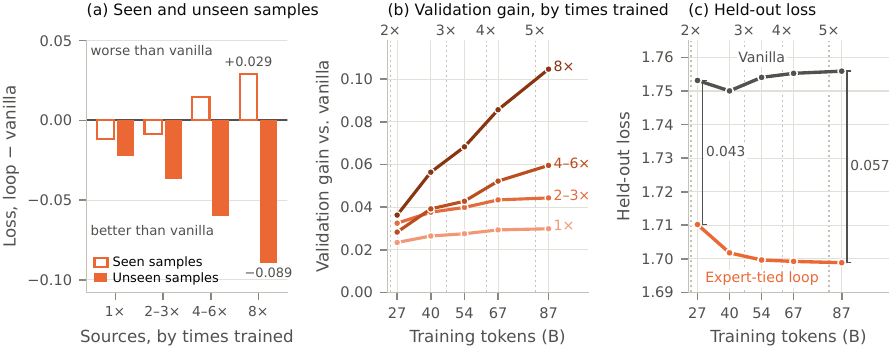}
    \caption{\textbf{In the SFT run the loop fits the training data less closely but generalizes better, the more so as the data repeat.} \textbf{(a)}~Loss of the loop minus that of the \vanilla model after 87B tokens, on seen (trained) and unseen (validation) samples, by how many times their source is trained. \textbf{(b)}~Validation gain of the loop over the \vanilla model, on sources grouped by how many times they are trained. \textbf{(c)}~Held-out loss; the numbers give the gap after 27B and after 87B tokens. In (b) and (c), top labels mark where the samples being drawn have been seen 2, 3, 4, and 5 times on average.}
    \label{fig:marks}
\end{figure}

\paragraph{Higher training loss, lower validation loss.} After 87B tokens the loop's training loss is \val{train-excess} higher than the \vanilla model's, yet its validation loss is \val{ho-gain} (\val{ho-gain-pct}\%) lower and its held-out loss \val{ood-gain} (\val{ood-gain-pct}\%) lower (Figures~\ref{fig:overview}b and~\ref{fig:marks}c). From its minimum at 27B tokens, the \vanilla model's validation loss rises by \val{rise-vanilla}, and the loop's by only \val{rise-exptied} (\Figref{fig:match}a).

\paragraph{Both effects grow with repetition.} While many samples are still new, the loop's training loss is the lower one; as repeated samples take over the batches, it crosses above the \vanilla model's at about \val{cross-tok}B tokens (\Figref{fig:overview}b). In a separate SFT run in which no sample repeats, the \modelloop's training loss stays below the \vanilla model's to the end (Appendix~\ref{app:norepeat}). The validation gain grows with repetition as well: between 27B and 87B tokens it grows from \val{gain-ep8-27} to \val{ho-gain-ep8} on sources trained eight times, and only from \val{gain-ep1-27} to \val{ho-gain-ep1} on sources trained once (\Figref{fig:marks}b). A direct comparison on seen and unseen samples shows both effects at once (\Figref{fig:marks}a): on the sources trained eight times, the loop's loss is \val{probe-seen-ep8} \emph{higher} than the \vanilla model's on seen samples and \val{probe-unseen-ep8} lower on unseen ones.

\paragraph{In the SFT run the \exptied generalizes best of the three loops.} After 87B tokens its held-out loss is \val{ood-gain} below the \vanilla model's, against \val{ml-ood-gain} for the \modelloop (\Figref{fig:sharing}b), and its validation loss on sources trained eight times is \val{ho-gain-ep8} below, against \val{ml-ho-gain-ep8}. The other two loops regularize as well: each ends with a higher training loss than the \vanilla model and a lower validation loss (\tabref{tab:app-sft}).

\subsection{Under Heavier Training, the Loop Overtakes Depth Upcycling}
\label{sec:reg-heavy}

Does a loop regularize through its added depth, or through the weights that its two passes share? A model of the same depth without shared weights separates the two: \upcyc, or, from scratch, the 18-layer model. In the SFT run \upcyc still generalizes nearly as well as the loop (\secref{sec:design}). Under the heavier training of the 12-layer model, depth without shared weights overfits, while the loop keeps its gain.

\begin{figure}[!htb]
    \centering
    \includegraphics[width=\linewidth]{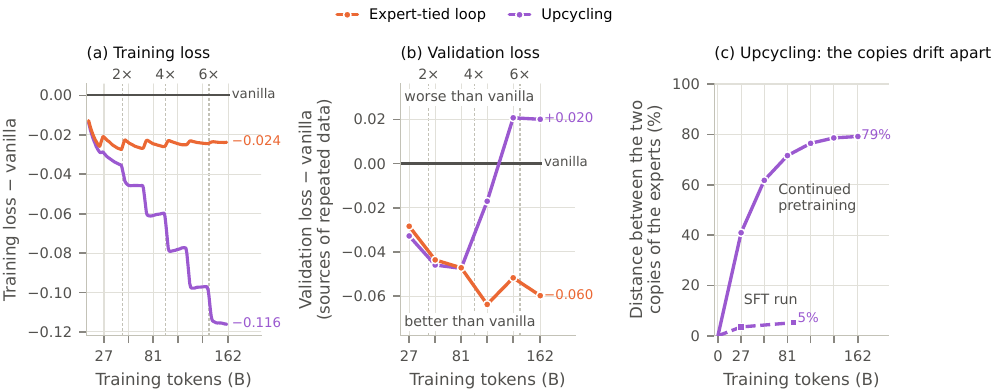}
    \caption{\textbf{In continued pretraining the loop leaves \upcyc behind.} \textbf{(a, b)}~The continued-pretraining run, as differences from the \vanilla model; top labels mark 2, 4, and 6 completed readings of the repeated data. \textbf{(a)}~Training loss (51-step centered mean). \textbf{(b)}~Validation loss on the sources of the repeated data. \textbf{(c)}~Distance between the two copies of the experts in \upcyc, relative to their norm: the copies start identical, stay close in the SFT run, and drift apart in the continued-pretraining run. The loop has a single copy.}
    \label{fig:heavy}
\end{figure}

\paragraph{In continued pretraining the loop leaves \upcyc behind.} \Upcyc fits the training data more and more closely: with every reading of the repeated data its training loss falls further below the loop's, to \val{a-train-gap} below at the end (\Figref{fig:heavy}a). Its validation loss on the sources of the repeated data tracks the loop's for the first three readings, then climbs and ends \val{a-up-above} above the \vanilla model's, while the loop's ends \val{a-loop-below} below (\Figref{fig:heavy}b).

\begin{figure}[!htb]
    \centering
    \includegraphics[width=\linewidth]{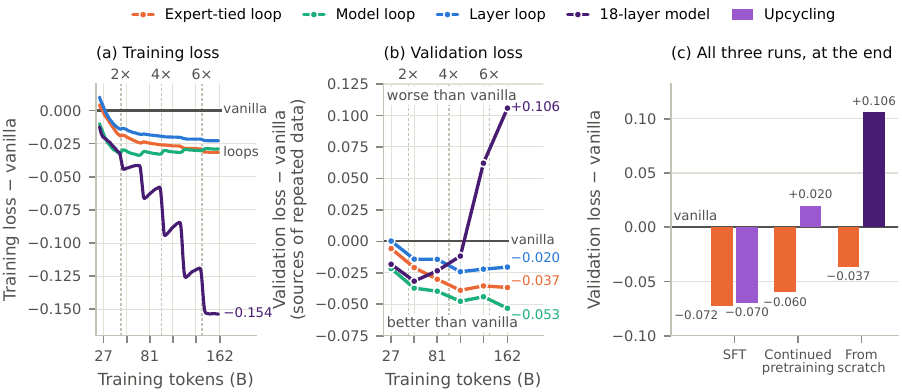}
    \caption{\textbf{From scratch, the same depth without shared weights overfits, and the loops keep their gain.} \textbf{(a, b)}~The from-scratch run, as differences from the \vanilla model; top labels mark 2, 4, and 6 completed readings of the repeated data. \textbf{(a)}~Training loss (51-step centered mean). \textbf{(b)}~Validation loss on the sources of the repeated data. \textbf{(c)}~Validation loss at the end of each run relative to the \vanilla model (for the 12-layer runs, on the sources of the repeated data), for the loop and for the model of the same depth without shared weights: \upcyc in SFT and continued pretraining, the 18-layer model from scratch.}
    \label{fig:scratch}
\end{figure}

\paragraph{From scratch, the same depth without shared weights overfits.} The 18-layer model reaches by far the lowest training loss, \val{s-train-deep18} against \val{s-train-exptied} for the loop (\Figref{fig:scratch}a). But its validation loss on the sources of the repeated data ends \val{s-deep-above} above the \vanilla model's, while the three loops end \val{s-loops-below-lo}--\val{s-loops-below-hi} below (\Figref{fig:scratch}b).

\paragraph{Overfitting tracks how far apart the weights of the two passes are.} The two copies of the experts in \upcyc start out identical. After the SFT run they are only \val{copy-sft-87}\% apart (\Figref{fig:heavy}c), and \upcyc ends just above the loop in validation loss; after continued pretraining they are \val{copy-a-162}\% apart, and it ends above the \vanilla model. From scratch the two passes are initialized independently, and the 18-layer model ends furthest above the \vanilla model (\Figref{fig:scratch}c). We hypothesize that a second pass regularizes through the tie between its weights and those of the first pass, which the loop keeps by construction.

\section{Looping Is Token-Efficient}
\label{sec:token}

\begin{figure}[!htb]
    \centering
    \includegraphics[width=\linewidth]{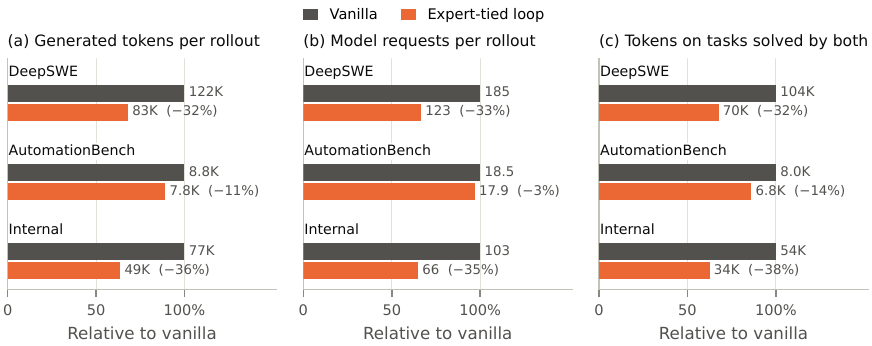}
    \caption{\textbf{The loop's rollouts are shorter, also on the tasks that both models solve.} The \vanilla model and the loop after 87B tokens; bars are relative to the \vanilla model. \textbf{(a)}~Tokens generated per rollout. \textbf{(b)}~Model requests per rollout. \textbf{(c)}~Tokens generated per passing rollout on the tasks that both models solve.}
    \label{fig:rollout}
\end{figure}

\textbf{With the loop, the 700B model does more with fewer tokens: it passes more tasks on all three benchmarks while generating \val{traj-ab-less}\% to \val{traj-int-less}\% fewer tokens per rollout} (Figures~\ref{fig:overview}c and~\ref{fig:rollout}; \tabref{tab:app-sft} has all pass rates).

\paragraph{More tasks solved, in shorter rollouts.} After 87B tokens the loop solves \val{dswe-exptied}\% of DeepSWE rollouts against \val{dswe-vanilla}\% for the \vanilla model, \val{ab-exptied}\% against \val{ab-vanilla}\% on AutomationBench, and \val{int-exptied}\% against \val{int-vanilla}\% on the internal benchmark (\Figref{fig:overview}c). It does so in shorter rollouts: it generates \val{tok-dswe-exptied}K tokens per rollout against \val{tok-dswe-vanilla}K on DeepSWE, \val{tok-ab-exptied}K against \val{tok-ab-vanilla}K on AutomationBench, and \val{tok-int-exptied}K against \val{tok-int-vanilla}K on the internal benchmark, \val{traj-dswe-less}\%, \val{traj-ab-less}\%, and \val{traj-int-less}\% fewer (\Figref{fig:rollout}a).

\paragraph{Fewer requests per rollout.} On the two coding benchmarks the loop ends a rollout in about a third fewer model requests: \val{req-dswe-exptied} per rollout against \val{req-dswe-vanilla} on DeepSWE, and \val{req-int-exptied} against \val{req-int-vanilla} on the internal benchmark, each about as long as the \vanilla model's (\Figref{fig:rollout}b).

\paragraph{The same tasks, solved with fewer tokens.} On the tasks that both models solve, a passing rollout of the loop generates \val{both-tok-dswe-exptied}K tokens against the \vanilla model's \val{both-tok-dswe-vanilla}K on DeepSWE, \val{both-tok-ab-exptied}K against \val{both-tok-ab-vanilla}K on AutomationBench, and \val{both-tok-int-exptied}K against \val{both-tok-int-vanilla}K on the internal benchmark: \val{both-dswe-less}\%, \val{both-ab-less}\%, and \val{both-int-less}\% fewer (\Figref{fig:rollout}c).

\newpage
\section{Related Work}
\label{sec:related}

\paragraph{Looped language models.} Layers have been shared across depth since the Universal Transformer~\citep{dehghani2019universal} and ALBERT~\citep{lan2020albert}. Recent work studies what looping adds computationally~\citep{giannou2023looped,yang2024looped,fan2025looped,geiping2025scaling,saunshi2025reasoning,zhu2025ouro} or converts pretrained models into looped ones~\citep{mcleish2026teaching,chen2026uploop}. PonderLM and PonderLM-2~\citep{zeng2026ponderlm,zeng2026ponderlm2} pretrain language models that run the whole model more than once per token and feed a continuous state from each pass into the input of the next. A recurring argument is that iterating in depth can stand in for reasoning spelled out in tokens~\citep{saunshi2025reasoning,geiping2025scaling,zhu2025ouro}; the shorter rollouts of \secref{sec:token} are in line with it. Shared-layer and looped MoE models have been trained from scratch~\citep{csordas2024moeut,wang2026smelt,gao2026loopie}, and closest to MiMiMo is a looped YOCO self-decoder~\citep{sun2026universalyoco}.

\paragraph{What to repeat and what to share.} \citet{takase2023lessons} compare a \textsc{Sequence} order of shared layers (1, 1, 2, 2, 3, 3), our \layerloop, with a \textsc{Cycle} order (1, 2, 3, 1, 2, 3), our \modelloop, and find neither consistently better; we find the \textsc{Cycle} order better in all three of our runs, from scratch included. \citet{bae2025relaxed} add low-rank modules for each repetition, which loosen the tie between the passes. In much smaller MoE models trained from scratch, the experts have been tied across layers while attention and routers stay separate~\citep{jaggi2026tying}, and across the passes of a loop in which each pass has attention of its own~\citep{wang2026foil}.

\paragraph{Upcycling and model growth.} Upcycling initializes a larger model from a trained one, originally an MoE from a dense checkpoint~\citep{komatsuzaki2023sparse}. In depth, \citet{du2024stacking} find stacking copies of the trained layers to be the best of the growth operators they compare, and better when the model is repeated as a whole than when each layer is copied in place, the ordering we find between the \modelloop and the \layerloop. Depth up-scaling duplicates a block of a pretrained LLM and continues pretraining~\citep{kim2024solar}.

\paragraph{Looping as regularization.} Soft weight sharing~\citep{nowlan1992simplifying} and tied embeddings~\citep{press2017using,inan2017tying} are classical structural regularizers. Memorization grows with duplication and precedes overfitting~\citep{carlini2023quantifying,tirumala2022memorization}. A penalty derived from looping pulls the weights of different blocks together~\citep{saunshi2025reasoning}.

\section{Conclusion}
\label{sec:conclusion}

We scaled looped language models to 700B parameters and compared three loops under controlled conditions. The loop that works best there repeats the whole block and shares only the experts between its two passes; HySparse2 with this loop is MiMiMo. At this scale looping is parameter-efficient: this loop adds less than 1\% to the parameter count and, in fine-tuning, ends with lower validation and held-out losses than depth upcycling, which adds \val{add-upcyc-pct}\%, and matches it on three agentic benchmarks. It is self-regularizing: in fine-tuning on repeated data the looped model fits the training data less closely than the unlooped model but generalizes better, and under heavier training of a smaller model, where depth without shared weights overfits, the loop overtakes depth upcycling. And it is token-efficient: the looped model passes more agentic tasks while generating fewer tokens per rollout.

\renewcommand{\bibsection}{\section*{\protect\phantomsection\refname}\addcontentsline{toc}{section}{\refname}}
{\def\bibfont{\footnotesize}\setlength{\bibsep}{3pt plus 1pt}
\bibliography{main}}
\appendix
\counterwithin{figure}{section}
\counterwithin{table}{section}
\section{Model, Loops, and Training}
\label{app:model}

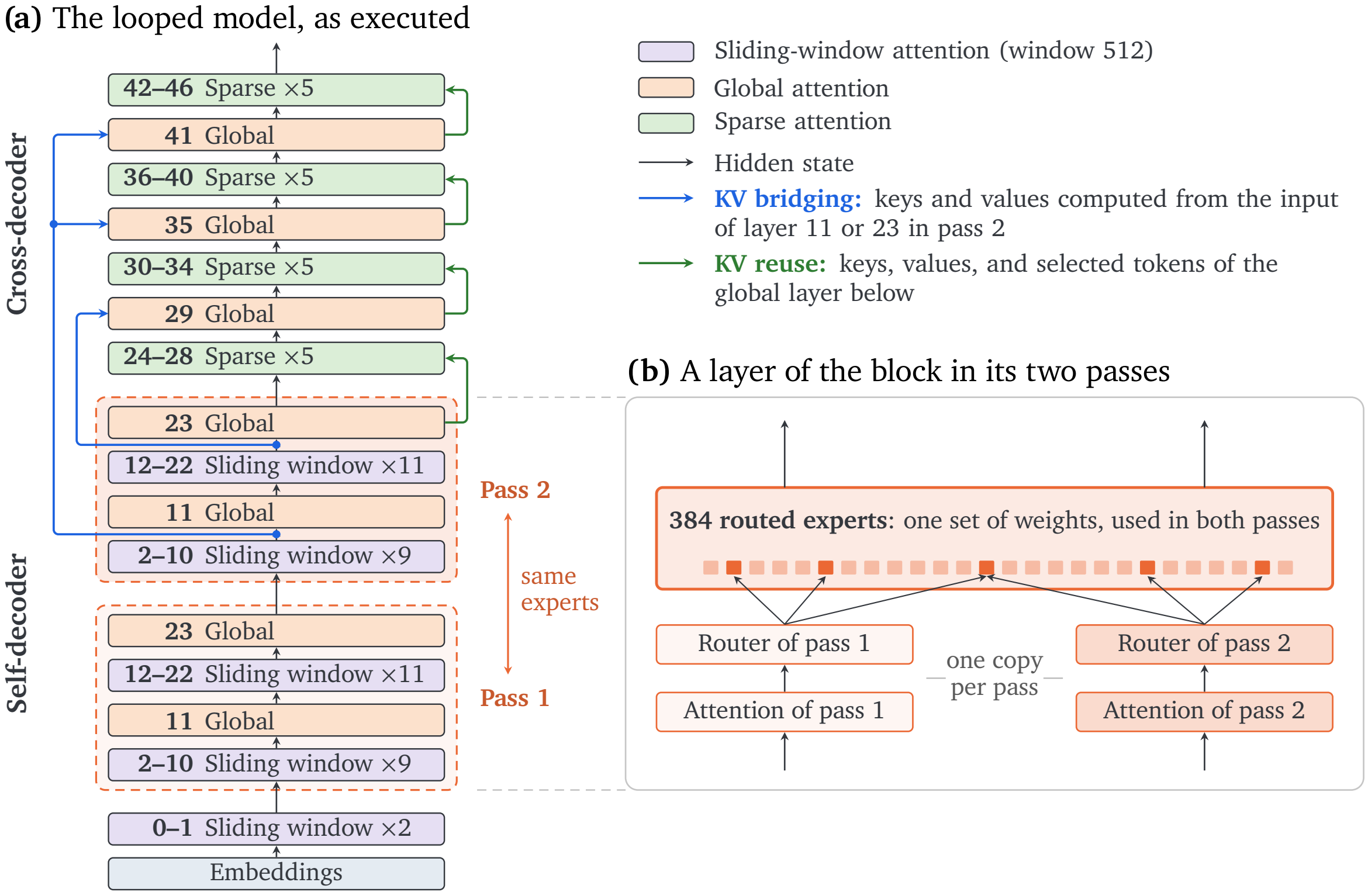
\begin{figure}[!htb]
    \centering
    \definecolor{archSWA}{HTML}{E6DFF3}%
\definecolor{archGlob}{HTML}{FCE1CC}%
\definecolor{archSpa}{HTML}{DBEED7}%
\definecolor{archEmb}{HTML}{E4EBF2}%
\definecolor{archInk}{HTML}{33373D}%
\definecolor{archBlue}{HTML}{1D63E0}%
\definecolor{archReuse}{HTML}{2E7D32}%
\providecommand{\archrow}[5]{\node[#2] (#1) at (0,#3) {\makebox[0.80cm][r]{\textbf{#4}}\hspace{0.45em}\makebox[2.55cm][l]{#5}};}%
\begin{tikzpicture}[x=1cm,y=0.92cm,font=\sffamily\scriptsize,
  archbox/.style={rectangle, rounded corners=1.5pt, draw=archInk, line width=0.45pt, minimum width=3.8cm, minimum height=0.36cm, inner sep=0pt, text=archInk},
  swa/.style={archbox, fill=archSWA}, glb/.style={archbox, fill=archGlob}, spa/.style={archbox, fill=archSpa}, emb/.style={archbox, fill=archEmb},
  hid/.style={-{Stealth[length=2.6pt,width=2.6pt]}, line width=0.5pt, archInk},
  brg/.style={-{Stealth[length=3.2pt,width=3pt]}, line width=0.7pt, archBlue, rounded corners=1.5pt},
  reu/.style={-{Stealth[length=3.2pt,width=3pt]}, line width=0.7pt, archReuse, rounded corners=1.5pt},
  pass/.style={rounded corners=3pt, draw=cExptied, line width=0.6pt, densely dashed},
  side/.style={font=\sffamily\footnotesize\bfseries, text=archInk, rotate=90},
  own/.style={rectangle, rounded corners=1.5pt, draw=cExptied, line width=0.5pt, minimum width=2.9cm, minimum height=0.44cm, inner sep=0pt, text=archInk},
  note/.style={font=\sffamily\scriptsize, text=gray!70!black},
  leg/.style={anchor=west, text width=7.1cm, align=left, inner sep=0pt, text=archInk}]
\node[anchor=west, font=\sffamily\small, inner sep=0pt] at (-3.10,10.50) {\textbf{(a)} The looped model, as executed};
\fill[cExptied!6, rounded corners=3pt] (-2.04,1.03) rectangle (2.04,3.30);
\fill[cExptied!14, rounded corners=3pt] (-2.04,3.59) rectangle (2.04,5.86);
\draw[pass] (-2.04,1.03) rectangle (2.04,3.30);
\draw[pass] (-2.04,3.59) rectangle (2.04,5.86);
\draw[brg] (0,5.275) -- (-2.26,5.275) -- (-2.26,6.89) -- (-1.9,6.89);
\draw[brg] (0,4.175) -- (-2.52,4.175) -- (-2.52,9.09) -- (-1.9,9.09);
\draw[brg] (-2.52,7.99) -- (-1.9,7.99);
\fill[archBlue] (-2.52,7.99) circle (1.3pt);
\node[emb] (r0) at (0,0) {Embeddings};
\archrow{r1}{swa}{0.55}{0--1}{Sliding window $\times$2}
\archrow{r2}{swa}{1.34}{2--10}{Sliding window $\times$9}
\archrow{r3}{glb}{1.89}{11}{Global}
\archrow{r4}{swa}{2.44}{12--22}{Sliding window $\times$11}
\archrow{r5}{glb}{2.99}{23}{Global}
\archrow{r6}{swa}{3.90}{2--10}{Sliding window $\times$9}
\archrow{r7}{glb}{4.45}{11}{Global}
\archrow{r8}{swa}{5.00}{12--22}{Sliding window $\times$11}
\archrow{r9}{glb}{5.55}{23}{Global}
\archrow{r10}{spa}{6.34}{24--28}{Sparse $\times$5}
\archrow{r11}{glb}{6.89}{29}{Global}
\archrow{r12}{spa}{7.44}{30--34}{Sparse $\times$5}
\archrow{r13}{glb}{7.99}{35}{Global}
\archrow{r14}{spa}{8.54}{36--40}{Sparse $\times$5}
\archrow{r15}{glb}{9.09}{41}{Global}
\archrow{r16}{spa}{9.64}{42--46}{Sparse $\times$5}
\foreach \a/\b in {r0/r1,r1/r2,r2/r3,r3/r4,r4/r5,r5/r6,r6/r7,r7/r8,r8/r9,r9/r10,r10/r11,r11/r12,r12/r13,r13/r14,r14/r15,r15/r16}{\draw[hid] (\a.north) -- (\b.south);}
\draw[hid] (r16.north) -- ++(0,0.38);
\fill[archBlue] (0,5.275) circle (1.3pt);
\fill[archBlue] (0,4.175) circle (1.3pt);
\foreach \a/\b in {r9/r10,r11/r12,r13/r14,r15/r16}{\draw[reu] (\a.east) -- ++(0.25,0) |- (\b.east);}
\node[side] at (-2.95,2.95) {Self-decoder};
\node[side] at (-2.95,7.99) {Cross-decoder};
\node[anchor=west, inner sep=0pt, font=\sffamily\scriptsize\bfseries, text=cExptied!85!black] at (2.30,2.165) {Pass 1};
\node[anchor=west, inner sep=0pt, font=\sffamily\scriptsize\bfseries, text=cExptied!85!black] at (2.30,4.725) {Pass 2};
\draw[{Stealth[length=2.6pt,width=2.6pt]}-{Stealth[length=2.6pt,width=2.6pt]}, line width=0.6pt, cExptied] (2.62,2.45) -- (2.62,4.44);
\node[anchor=west, inner sep=0pt, align=left, font=\sffamily\scriptsize, text=cExptied!85!black] at (2.76,3.445) {same\\[-1pt]experts};
\fill[archSWA, draw=archInk, line width=0.45pt, rounded corners=1.2pt] (4.10,9.99) rectangle ++(0.62,0.24);
\node[leg] at (4.95,10.11) {Sliding-window attention (window 512)};
\fill[archGlob, draw=archInk, line width=0.45pt, rounded corners=1.2pt] (4.10,9.55) rectangle ++(0.62,0.24);
\node[leg] at (4.95,9.67) {Global attention};
\fill[archSpa, draw=archInk, line width=0.45pt, rounded corners=1.2pt] (4.10,9.11) rectangle ++(0.62,0.24);
\node[leg] at (4.95,9.23) {Sparse attention};
\draw[hid] (4.10,8.75) -- ++(0.62,0);
\node[leg] at (4.95,8.75) {Hidden state};
\draw[brg] (4.10,8.31) -- ++(0.62,0);
\node[leg, anchor=north west] at (4.95,8.44) {\textcolor{archBlue}{\textbf{KV bridging:}} keys and values computed from the input of layer 11 or 23 in pass 2};
\draw[reu] (4.10,7.51) -- ++(0.62,0);
\node[leg, anchor=north west] at (4.95,7.64) {\textcolor{archReuse}{\textbf{KV reuse:}} keys, values, and selected tokens of the global layer below};
\draw[gray!55, line width=0.4pt, densely dashed] (2.27,1.03) -- (3.95,1.03) (2.27,5.86) -- (3.95,5.86);
\draw[rounded corners=4pt, draw=gray!45, line width=0.5pt, fill=white] (3.95,1.03) rectangle (12.30,5.86);
\node[anchor=west, font=\sffamily\small, inner sep=0pt] at (3.95,6.16) {\textbf{(b)} A layer of the block in its two passes};
\draw[rounded corners=2pt, draw=cExptied, line width=0.9pt, fill=cExptied!14] (4.30,3.50) rectangle (11.95,4.75);
\foreach \i in {0,...,25}{\fill[cExptied!45, rounded corners=0.4pt] ({4.83+0.26*\i},3.68) rectangle ++(0.17,0.17);}
\foreach \i in {1,5,12,19,24}{\fill[cExptied, rounded corners=0.4pt] ({4.83+0.26*\i},3.68) rectangle ++(0.17,0.17);}
\node[inner sep=0pt, text=archInk] at (8.125,4.33) {\textbf{384 routed experts}: one set of weights, used in both passes};
\node[own, fill=cExptied!6] (a1) at (5.75,1.99) {Attention of pass 1};
\node[own, fill=cExptied!6] (g1) at (5.75,2.82) {Router of pass 1};
\node[own, fill=cExptied!24] (a2) at (10.50,1.99) {Attention of pass 2};
\node[own, fill=cExptied!24] (g2) at (10.50,2.82) {Router of pass 2};
\draw[hid] (5.75,1.27) -- (a1.south);
\draw[hid] (a1.north) -- (g1.south);
\draw[hid] (10.50,1.27) -- (a2.south);
\draw[hid] (a2.north) -- (g2.south);
\foreach \i in {1,5,12}{\draw[hid, line width=0.4pt] (g1.north) -- ({4.915+0.26*\i},3.66);}
\foreach \i in {12,19,24}{\draw[hid, line width=0.4pt] (g2.north) -- ({4.915+0.26*\i},3.66);}
\draw[hid] (5.75,4.75) -- (5.75,5.58);
\draw[hid] (10.50,4.75) -- (10.50,5.58);
\node[note, align=center, inner sep=0pt] (cp) at (8.125,2.405) {one copy\\[-1pt]per pass};
\draw[gray!60, line width=0.4pt] (cp.west) -- ++(-0.22,0) (cp.east) -- ++(0.22,0);
\end{tikzpicture}%
    \caption{\textbf{MiMiMo, unrolled.} \textbf{(a)}~The model of \Figref{fig:variants}a unrolled: the layers in their order of execution, from bottom to top; the attention layout follows HySparse2~\citep{hysparse2}. Layers 2--23 are executed twice, and the second pass reads the output of the first. Each pass computes its own keys and values, and the cross-decoder reads only the second pass: its global layers build their keys and values from the input that layer 11 or 23 receives in that pass (KV bridging), and each group of sparse layers reuses the keys, values, and selected tokens of the global layer below it (KV reuse). \textbf{(b)}~Both passes of a layer use the same routed experts. Everything else in the layer exists once per pass; of these copies, only attention and the router are drawn.}
    \label{fig:arch}
\end{figure}

\paragraph{Base model.} The base model is a mixture-of-experts (MoE) language model with about 700B parameters (\val{total-b}B, including about 139B in hashed n-gram embedding tables and small vision and audio encoders), about 24B of them active per token. It has 47 transformer layers, numbered 0--46, with hidden size 4096. Layer 0 has a dense MLP\@. Layers 1--46 are MoE layers~\citep{shazeer2017outrageously,fedus2022switch} with 384 routed experts, of which each token uses 8, and one expert that every token uses. Residual connections use four hyper-connection streams~\citep{zhu2025hyperconnections,xie2026mhc}, and hashed 2-gram and 3-gram embeddings~\citep{huang2025overtokenized} are added at the input and again at layers 11 and 23. Attention follows HySparse2~\citep{hysparse2} (\Figref{fig:arch}a): layers 0--23, the self-decoder, are sliding-window layers (window 512) except for two global layers, 11 and 23. Layers 24--46, the cross-decoder, compute no keys and values from their own hidden states: the three global layers among them, 29, 35, and 41, build theirs from the inputs of layers 11 and 23, and each group of five sparse layers reuses the keys, values, and selected tokens of the global layer below it. The SFT runs start from a pretraining checkpoint at 256K context.

\paragraph{The \exptied.} The second pass over layers 2--23 takes the output of the first pass as its input. The two passes share the routed experts of each layer. Each pass has its own copy of everything else in the layer: attention, the router, the expert that every token uses, the projections into and out of the latent space of the experts, normalization, and residual-mixing parameters. Both copies start from the pretrained layer, and the extra copy adds \val{add-exptied-b-2}B parameters (\val{add-exptied-pct}\%; \Figref{fig:arch}b). Each pass computes its own keys and values, and the layers after the block read only the second pass: their global layers build their keys and values from the inputs that layers 11 and 23 receive in that pass.

\paragraph{Compared models.} \Upcyc gives each pass its own copy of every layer of the block, routed experts included, which adds \val{add-upcyc-b-1}B parameters (\val{add-upcyc-pct-1}\%), \val{block-experts-b}B of them routed experts. The \modelloop shares every parameter between the passes, and the \layerloop applies each layer of the block twice in a row with the same weights.

\paragraph{Training.} The SFT runs use a global batch of 64 packed sequences of $2^{20}$ (1M) tokens, 67M tokens per step. Matrix parameters use Muon~\citep{jordan2024muon,liu2025muon} and all others AdamW~\citep{loshchilov2019decoupled}. The peak learning rate is $5\times10^{-5}$, reached after 75 warm-up steps and decayed linearly toward $5\times10^{-6}$ at the end of training (step 1300, 87B tokens). Weight decay is 0.1 and gradients are clipped at norm 2.0. The \layerloop was stopped at step 1084, and its last checkpoint is at step 1000 (67B tokens). On the same number of GPUs, a training step of the \modelloop took about $1.7\times$ as long as a \vanilla step, against 69/47, about $1.5\times$, in layer executions.

\newpage
\section{Data and Evaluation}
\label{app:setup}

\paragraph{Data.} The SFT data come from 158 sources covering software engineering, web and visual design and other content creation, general-assistant and computer-use tasks, and research. A sample averages about 84K tokens, about a third of which are supervised (reasoning, tool calls, and final responses). The data recipe assigns each source between one and eight epochs, and each source contributes a fixed subset of about a fifth of its samples. The mean number of times the samples being drawn have been seen, the current draw included, reaches 2, 3, 4, and 5 after \val{seen-reach-2}B, \val{seen-reach-3}B, \val{seen-reach-4}B, and \val{seen-reach-5}B tokens.

\paragraph{Validation and held-out sets.} The validation set is built from the samples of each training source that the run never draws, about 80\% of each source, after removing any sample that shares its user query or a long tool output with a trained sample. Its 8555 trajectories cover 157 of the 158 sources: 28 sources trained once, 72 trained two to three times, 35 trained four to six times, and 22 trained eight times. The held-out set has 5047 trajectories from 36 sources outside the training mixture, produced by a different data pipeline, in design, general assistance, research, robotics, and code; most of these domains also occur in training. It is deduplicated against the training data in the same way.

\paragraph{Seen and unseen samples.} For \Figref{fig:marks}a we score, after 87B tokens, one sample that was drawn during training from each of \val{probe-n-seen} sources and one validation sample from each of \val{probe-n-unseen} sources. We compare models on the same samples, and never the two kinds of samples with each other. The training-loss curve of \Figref{fig:overview}b is a 51-step centered mean of the difference on the same batches, from 17B tokens on.

\paragraph{Agentic benchmarks.} The models are served in 8-bit floating point (FP8) with a 512K-token context and sampled with the server defaults. DeepSWE~\citep{deepswe} has 113 repository-level software-engineering tasks graded by hidden tests; we run three rollouts per task with a four-hour limit. AutomationBench~\citep{automationbench} asks an agent to carry out multi-application business workflows through REST APIs; we use its public 600-task set with one rollout per task and at most 50 steps. The internal benchmark has 200 feature requests in 167 repositories, graded by hidden tests, with three rollouts per task and a three-hour limit. We run the two public benchmarks with our own agent harness. Tokens per rollout are all tokens that the model generates over the requests of a rollout, reasoning included, averaged over all rollouts of a benchmark. For \Figref{fig:rollout}c, a model solves a task if at least one of its rollouts passes; on the tasks that both models solve (\val{both-n-dswe} of 113 in DeepSWE, \val{both-n-ab} of 600 in AutomationBench, and \val{both-n-int} of 200 in the internal benchmark), we average the tokens of each model's passing rollouts within a task and then over the tasks.

\section{The 12-Layer Runs}
\label{app:heavy}

\paragraph{Model and loops.} Both 12-layer runs use a text-only model of the same family as the SFT model, without hashed n-gram embeddings: 12 layers, hidden size 1408, \val{a-params-1}B parameters. Layer 0 has a dense MLP\@; layers 1--11 are MoE layers with 512 routed experts, of which each token uses 8. Layer 6 attends to the whole context, the other layers use sliding-window attention (window 512), and layers 7--11 compute their keys and values from the input of layer 6. The second pass covers layers 1--6, which gives 18 layer executions instead of 12, and the layers after the block read the second pass. The loops and \upcyc are defined as in the SFT run; the \exptied adds \val{a-add-exptied}\% to the parameter count and \upcyc \val{a-add-upcyc}\%. In the from-scratch run every model is initialized randomly. Its 18-layer model has the architecture of the \upcycmodel, with the two copies of layers 1--6 initialized independently, and the two per-pass copies of the \exptied's other weights are initialized independently as well.

\paragraph{Data and training.} The starting checkpoint of the continued-pretraining run was pretrained for 162B tokens on web and code text in which every document is read once. Both runs train for 162B tokens (2416 steps of 2048 sequences of $2^{15}$ (32K) tokens) on the same data. A fixed subset of the web and code sources rated as high quality, about 20B tokens, supplies \val{a-rep-share}\% of the tokens and is read \val{a-reads} times; the other 15\% are documents of the other sources, each read once in the run. All models of a run see the same batches. In the continued-pretraining run the learning rate rises over 242 steps to a peak of $1.5\times10^{-3}$, \val{a-lr-ratio-pre} times the peak of the pretraining run, and decays linearly to $10^{-5}$. The from-scratch run uses the schedule of the original pretraining: the same warm-up and decay, with a peak of $\val{s-lr-peak}\times10^{-3}$.

\paragraph{Evaluation.} Validation losses are on 668M tokens of documents that no run trains on: one quarter each from high-quality web, high-quality code, other web, and other code sources. For the high-quality sources, from which the repeated data are drawn, and for the other sources we report the mean of the web and the code loss. The held-out loss is the mean loss over four test sets: academic documents in English, in Chinese, and in several languages, and 1,458 code repositories.

\paragraph{Distance between the two copies.} For \Figref{fig:heavy}c we compare the two copies of the routed experts in the \upcycmodel, $W_1$ of the first pass and $W_2$ of the second, by $\lVert W_1 - W_2\rVert / \lVert W_2\rVert$ (Frobenius norms over the expert weight matrices of all layers of the block), read from the full-precision weights of the training checkpoints. The continued-pretraining run is measured on all experts of layers 1--6, and the SFT run on 24 of the 384 experts of each of layers 2--23.

\section{SFT without Repetition}
\label{app:norepeat}

A separate SFT run trains on the same 158 sources for one epoch, drawing on all samples of a source where needed so that no sample is seen twice; it starts from a later pretraining checkpoint. Only the \vanilla model and the \modelloop were trained in this setting. The \modelloop's training loss is below the \vanilla model's at every step from 20B tokens to the end of the run at 100B tokens, by \val{nr-train-gap} at the end. After 67B tokens it solves \val{nr-dswe-loop}\% of DeepSWE rollouts against \val{nr-dswe-vanilla}\% (five rollouts per task), and its held-out loss is \val{nr-ood-gain} lower.

\newpage
\section{Full Results}
\label{app:results}

\begin{table}[H]
    \centering
    \small
    \setlength{\tabcolsep}{3.6pt}
    \begin{tabular}{@{}lrrrrr@{\hspace{16pt}}rrrrr@{}}
    \toprule
    \textbf{Training tokens} & 27B & 40B & 54B & 67B & 87B & 27B & 40B & 54B & 67B & 87B \\
    \midrule
    & \multicolumn{5}{c}{\textit{Training loss}} & \multicolumn{5}{c}{\textit{DeepSWE (\%)}} \\
    \Vanilla & 0.494 & 0.444 & 0.407 & 0.368 & 0.333 & 4.7 & 12.7 & 17.1 & 18.9 & 23.0 \\
    \Upcyc & 0.482 & 0.436 & 0.402 & 0.365 & 0.330 & 19.2 & 33.9 & 42.8 & 41.3 & 45.1 \\
    \Exptied & 0.485 & 0.442 & 0.412 & 0.379 & 0.347 & 21.8 & 30.4 & 35.1 & 41.0 & 44.0 \\
    \Modelloop & 0.492 & 0.447 & 0.416 & 0.382 & 0.350 & 19.5 & 33.0 & 33.6 & 38.9 & 37.2 \\
    \Layerloop & 0.493 & 0.447 & 0.414 & 0.377 & \multicolumn{1}{c@{\hspace{16pt}}}{--} & 7.7 & 22.1 & 23.0 & 22.7 & \multicolumn{1}{c@{}}{--} \\
    \midrule
    & \multicolumn{5}{c}{\textit{Validation loss}} & \multicolumn{5}{c}{\textit{AutomationBench (\%)}} \\
    \Vanilla & 0.562 & 0.574 & 0.586 & 0.614 & 0.643 & \multicolumn{1}{c}{--} & \multicolumn{1}{c}{--} & \multicolumn{1}{c}{--} & 36.5 & 35.8 \\
    \Upcyc & 0.528 & 0.530 & 0.539 & 0.552 & 0.573 & \multicolumn{1}{c}{--} & \multicolumn{1}{c}{--} & 39.8 & 42.7 & 44.8 \\
    \Exptied & 0.529 & 0.529 & 0.535 & 0.551 & 0.571 & \multicolumn{1}{c}{--} & \multicolumn{1}{c}{--} & 40.5 & 42.7 & 44.3 \\
    \Modelloop & 0.537 & 0.537 & 0.542 & 0.560 & 0.582 & \multicolumn{1}{c}{--} & \multicolumn{1}{c}{--} & 40.7 & 40.3 & 40.5 \\
    \Layerloop & 0.552 & 0.559 & 0.569 & 0.587 & \multicolumn{1}{c@{\hspace{16pt}}}{--} & \multicolumn{1}{c}{--} & \multicolumn{1}{c}{--} & \multicolumn{1}{c}{--} & 38.0 & \multicolumn{1}{c@{}}{--} \\
    \midrule
    & \multicolumn{5}{c}{\textit{Held-out loss}} & \multicolumn{5}{c}{\textit{Internal benchmark (\%)}} \\
    \Vanilla & 1.753 & 1.750 & 1.754 & 1.755 & 1.756 & \multicolumn{1}{c}{--} & \multicolumn{1}{c}{--} & \multicolumn{1}{c}{--} & 40.2 & 40.5 \\
    \Upcyc & 1.710 & 1.702 & 1.702 & 1.702 & 1.702 & \multicolumn{1}{c}{--} & \multicolumn{1}{c}{--} & 48.0 & 47.8 & 47.2 \\
    \Exptied & 1.710 & 1.702 & 1.700 & 1.699 & 1.699 & \multicolumn{1}{c}{--} & \multicolumn{1}{c}{--} & 48.5 & 48.0 & 49.7 \\
    \Modelloop & 1.728 & 1.713 & 1.712 & 1.711 & 1.710 & \multicolumn{1}{c}{--} & \multicolumn{1}{c}{--} & 43.8 & 48.0 & 48.2 \\
    \Layerloop & 1.742 & 1.737 & 1.739 & 1.738 & \multicolumn{1}{c@{\hspace{16pt}}}{--} & \multicolumn{1}{c}{--} & \multicolumn{1}{c}{--} & \multicolumn{1}{c}{--} & 43.0 & \multicolumn{1}{c@{}}{--} \\
    \bottomrule
\end{tabular}

    \caption{\textbf{All models of the SFT run over training}: losses (left) and pass rates (right). Training loss is the mean over the 31 steps centered on the checkpoint, and over the last 100 steps at the end. Differences quoted in the text are computed before rounding. ``--'' marks evaluations that were not run; the \layerloop has no checkpoint after 67B tokens.}
    \label{tab:app-sft}
\end{table}

\begin{table}[H]
    \centering
    \footnotesize
    \setlength{\tabcolsep}{3.2pt}
    \begin{tabular}{@{}lcccccc@{\hspace{14pt}}cccccc@{}}
    \toprule
    \makecell[l]{\textbf{Training tokens}\\(readings)} & \makecell{27B\\(1.1)} & \makecell{54B\\(2.3)} & \makecell{81B\\(3.4)} & \makecell{107B\\(4.6)} & \makecell{134B\\(5.7)} & \makecell{162B\\(6.9)} & \makecell{27B\\(1.1)} & \makecell{54B\\(2.3)} & \makecell{81B\\(3.4)} & \makecell{107B\\(4.6)} & \makecell{134B\\(5.7)} & \makecell{162B\\(6.9)} \\
    \midrule
    & \multicolumn{6}{c}{\textit{Training loss}} & \multicolumn{6}{c}{\textit{Validation loss, sources of the repeated data}} \\
    \Vanilla & 1.158 & 1.080 & 1.014 & 0.946 & 0.873 & 0.796 & 1.187 & 1.198 & 1.231 & 1.278 & 1.328 & 1.417 \\
    \Upcyc & 1.129 & 1.035 & 0.953 & 0.868 & 0.776 & 0.680 & 1.154 & 1.152 & 1.184 & 1.261 & 1.349 & 1.437 \\
    \Exptied & 1.137 & 1.056 & 0.989 & 0.921 & 0.849 & 0.772 & 1.159 & 1.154 & 1.184 & 1.214 & 1.277 & 1.357 \\
    \Modelloop & 1.143 & 1.061 & 0.995 & 0.928 & 0.856 & 0.780 & 1.164 & 1.156 & 1.195 & 1.220 & 1.281 & 1.363 \\
    \Layerloop & 1.149 & 1.068 & 1.001 & 0.932 & 0.858 & 0.781 & 1.169 & 1.171 & 1.207 & 1.252 & 1.317 & 1.382 \\
    \midrule
    & \multicolumn{6}{c}{\textit{Validation loss, other sources}} & \multicolumn{6}{c}{\textit{Held-out loss}} \\
    \Vanilla & 1.458 & 1.461 & 1.465 & 1.469 & 1.469 & 1.476 & 2.151 & 2.169 & 2.236 & 2.264 & 2.278 & 2.290 \\
    \Upcyc & 1.432 & 1.427 & 1.427 & 1.437 & 1.440 & 1.440 & 2.055 & 2.051 & 2.099 & 2.148 & 2.167 & 2.145 \\
    \Exptied & 1.436 & 1.430 & 1.432 & 1.430 & 1.433 & 1.437 & 2.071 & 2.068 & 2.112 & 2.108 & 2.132 & 2.114 \\
    \Modelloop & 1.440 & 1.434 & 1.439 & 1.437 & 1.439 & 1.445 & 2.096 & 2.073 & 2.134 & 2.136 & 2.163 & 2.152 \\
    \Layerloop & 1.445 & 1.443 & 1.448 & 1.452 & 1.455 & 1.455 & 2.106 & 2.110 & 2.159 & 2.190 & 2.209 & 2.188 \\
    \bottomrule
\end{tabular}

    \caption{\textbf{The continued-pretraining run over training}; in parentheses, how many times the repeated data have been read. Training loss is the mean over the 101 steps centered on the checkpoint, and over the last 100 steps at the end.}
    \label{tab:app-heavy}
\end{table}

\begin{table}[H]
    \centering
    \footnotesize
    \setlength{\tabcolsep}{3.2pt}
    \begin{tabular}{@{}lcccccc@{\hspace{14pt}}cccccc@{}}
    \toprule
    \makecell[l]{\textbf{Training tokens}\\(readings)} & \makecell{27B\\(1.1)} & \makecell{54B\\(2.3)} & \makecell{81B\\(3.4)} & \makecell{107B\\(4.6)} & \makecell{134B\\(5.7)} & \makecell{162B\\(6.9)} & \makecell{27B\\(1.1)} & \makecell{54B\\(2.3)} & \makecell{81B\\(3.4)} & \makecell{107B\\(4.6)} & \makecell{134B\\(5.7)} & \makecell{162B\\(6.9)} \\
    \midrule
    & \multicolumn{6}{c}{\textit{Training loss}} & \multicolumn{6}{c}{\textit{Validation loss, sources of the repeated data}} \\
    \Vanilla & 1.513 & 1.298 & 1.193 & 1.099 & 0.997 & 0.883 & 1.478 & 1.313 & 1.277 & 1.303 & 1.349 & 1.456 \\
    18-layer model & 1.493 & 1.255 & 1.130 & 1.011 & 0.877 & 0.729 & 1.460 & 1.282 & 1.254 & 1.291 & 1.411 & 1.561 \\
    \Exptied & 1.511 & 1.278 & 1.168 & 1.072 & 0.969 & 0.851 & 1.472 & 1.292 & 1.247 & 1.264 & 1.314 & 1.419 \\
    \Modelloop & 1.495 & 1.267 & 1.161 & 1.068 & 0.967 & 0.854 & 1.456 & 1.276 & 1.238 & 1.255 & 1.305 & 1.402 \\
    \Layerloop & 1.515 & 1.284 & 1.174 & 1.079 & 0.976 & 0.860 & 1.478 & 1.299 & 1.263 & 1.278 & 1.327 & 1.435 \\
    \midrule
    & \multicolumn{6}{c}{\textit{Validation loss, other sources}} & \multicolumn{6}{c}{\textit{Held-out loss}} \\
    \Vanilla & 1.836 & 1.653 & 1.598 & 1.581 & 1.573 & 1.580 & 2.738 & 2.399 & 2.354 & 2.352 & 2.373 & 2.407 \\
    18-layer model & 1.817 & 1.622 & 1.566 & 1.550 & 1.555 & 1.559 & 2.723 & 2.360 & 2.297 & 2.302 & 2.373 & 2.385 \\
    \Exptied & 1.832 & 1.635 & 1.572 & 1.551 & 1.542 & 1.548 & 2.722 & 2.365 & 2.290 & 2.274 & 2.293 & 2.316 \\
    \Modelloop & 1.821 & 1.624 & 1.563 & 1.543 & 1.535 & 1.540 & 2.703 & 2.318 & 2.255 & 2.242 & 2.271 & 2.310 \\
    \Layerloop & 1.839 & 1.641 & 1.581 & 1.559 & 1.550 & 1.556 & 2.737 & 2.386 & 2.321 & 2.305 & 2.315 & 2.346 \\
    \bottomrule
\end{tabular}

    \caption{\textbf{The from-scratch run over training}, as in \tabref{tab:app-heavy}.}
    \label{tab:app-scratch}
\end{table}

\end{document}